\documentclass[11pt,a4paper]{article}
\usepackage[margin=26mm,top=24mm,bottom=25mm,footskip=12mm]{geometry}
\usepackage[T1]{fontenc}
\usepackage{amsmath,amssymb}
\usepackage{newtxtext,newtxmath}
\usepackage{microtype}
\usepackage{graphicx,booktabs,multirow,xcolor}
\usepackage[numbers,sort&compress]{natbib}
\usepackage[linesnumbered,ruled,lined]{algorithm2e}
\usepackage[font=small,labelfont=bf,skip=5pt]{caption}
\usepackage{placeins}
\usepackage[hidelinks,pdfencoding=auto]{hyperref}
\hypersetup{
  pdftitle={Evolvable Out-Of-Distribution Detection},
  pdfauthor={Haiyun Yao, Tingting Yu, Rui Chen, Hang Zhang, Tao Luo, Changqing Zhang, Zongbo Han},
  pdfkeywords={Out-of-Distribution Detection, Vision-Language Model}
}
\definecolor{deepgray}{gray}{0.1}

\title{\bfseries Evolvable Out-Of-Distribution Detection}
\author{%
  Haiyun Yao\textsuperscript{1}, Tingting Yu\textsuperscript{2}, Rui Chen\textsuperscript{2}, Hang Zhang\textsuperscript{3},\\[2pt]
  Tao Luo\textsuperscript{4,*}, Changqing Zhang\textsuperscript{1}, Zongbo Han\textsuperscript{5,*}\\[8pt]
  \begin{minipage}{0.96\textwidth}
    \centering\fontsize{9.5}{12}\selectfont
    \textsuperscript{1}College of Intelligence and Computing, Tianjin University, Tianjin, China\\
    \textsuperscript{2}Beijing Institute of Control Engineering and Beijing Sunwise Information Technology Ltd, Beijing, China\\
    \textsuperscript{3}National Key Laboratory of Complex System Control and Intelligent Agent Cooperation, Beijing, China\\
    \textsuperscript{4}School of Cyber Security, Tianjin University, Tianjin 300072, China\\
    \textsuperscript{5}Beijing University of Posts and Telecommunications, No. 10 Xitucheng Road,\\
    Haidian District, Beijing 100876, China\\[5pt]
    \textsuperscript{*}Corresponding authors\quad
    \href{mailto:luo_tao@tju.edu.cn}{\texttt{luo\_tao@tju.edu.cn}} (Tao Luo)\quad
    \href{mailto:zongbo@bupt.edu.cn}{\texttt{zongbo@bupt.edu.cn}} (Zongbo Han)
  \end{minipage}}
\date{}

\begin{document}
\maketitle
\begin{abstract}
Out-of-distribution (OOD) detection is crucial for the reliable deployment of machine learning models. Traditional methods typically rely on fixed knowledge acquired during training, which limits their ability to generalize across diverse and unpredictable OOD scenarios encountered in real-world deployment. To address this limitation, we propose a novel framework that enables OOD detectors to continuously evolve and learn from test environments after deployment. Our approach represents OOD knowledge through textual descriptions and leverages large language models (LLMs) to dynamically optimize these descriptions during testing. We introduce a semantic-induced optimization algorithm that combines cosine similarity scores with OOD descriptions to prompt LLMs to generate refined descriptions through in-context learning. This effectively optimizes the OOD description set while maintaining interpretability and mitigating the risk of catastrophic forgetting. Extensive experiments demonstrate that our framework achieves competitive performance across multiple large-scale benchmarks.
\end{abstract}

\section{Introduction}
\label{sec:intro}
Machine learning models face significant challenges when deployed in open environments, particularly with out-of-distribution (OOD) samples. Modern neural networks are often prone to making overconfident and, consequently, unreliable predictions for OOD inputs. This issue raises substantial safety concerns in high-stakes applications such as autonomous driving~\citep{drive} and medical diagnosis~\citep{Liang2022}. To ensure the reliability of model outputs, it is crucial not only to achieve good performance on in-distribution (ID) samples but also to detect potential OOD samples, thus avoiding erroneous decisions during testing. Consequently, OOD detection has emerged as a critical challenge for the secure deployment of machine learning models~\citep{safety1, safety2, Li2022, Liu2023}.

\begin{figure}[!htb]
    \centering
    \includegraphics[width=1\textwidth]{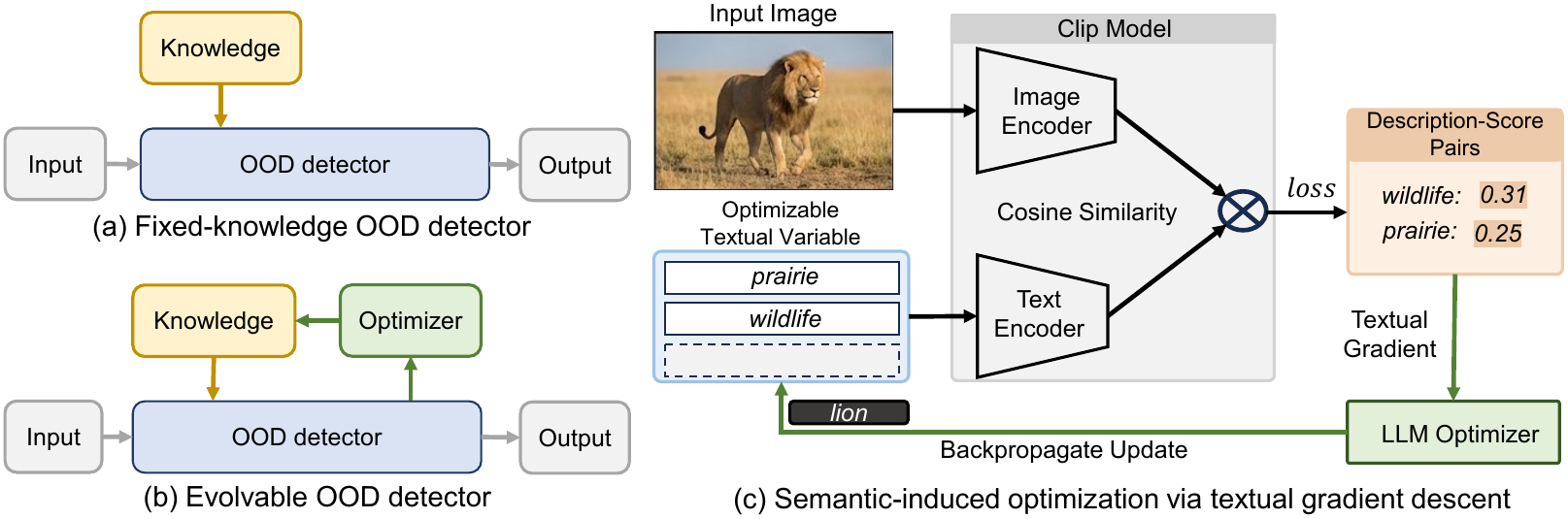}
    \caption{
(a) Existing OOD detectors rely on fixed knowledge to identify OOD test samples in unknown environments. (b) We propose an evolvable OOD detection framework that updates its OOD knowledge during testing to improve detection capability. (c) Semantic-induced optimization via textual gradient descent. We view the CLIP similarity scores as a feedback signal. By pairing descriptions with their scores, we construct a "gradient context" that enables the LLM (acting as an optimizer) to "backpropagate" semantic feedback, iteratively updating the OOD descriptions to minimize detection error at test time.
    }
    \label{fig1}
\end{figure}

Some methods \citep{MSP,mahala,ODIN} build OOD detectors using ID information but suffer from overconfidence due to the lack of knowledge about unknown OOD data during training. While auxiliary outlier datasets have been used as proxies for unknown OOD \citep{oe,POEM}, their limited diversity fails to capture the wide range of real-world OOD scenarios, leading to unstable performance. Some methods \citep{wood,twobird} assume access to unlabeled test data during training, which introduces practical challenges: acquiring test data raises privacy concerns, and it requires the OOD distribution to remain fixed in deployment. In contrast, real-world OOD scenarios are highly diverse and unpredictable. As shown in Fig.~\ref{fig1}(a), existing methods are constrained by their reliance on fixed knowledge, making them ineffective for generalizing across varied OOD scenarios. This limitation can be summarized as follows: \textit{a detector with fixed knowledge struggles to generalize effectively across diverse, unknown OOD scenarios.}

To address this challenge, we introduce a practical framework: \textit{constructing an evolvable OOD detector capable of continuously learning from test environments after deployment.} As shown in Fig.~\ref{fig1}(b), in contrast to conventional OOD detectors that rely on fixed prior knowledge, our framework dynamically updates its OOD knowledge during testing. Specifically, we demonstrate how a zero-shot OOD detector based on CLIP model can progressively enhance its performance through online learning. The OOD detector is initialized with an OOD description set, consisting of a collection of textual descriptions that are semantically distinct from the ID labels.  After deployment, we continuously update the OOD description set through online learning based on the encountered OOD data, allowing it to better represent the OOD sample of the current deployment environment. As the OOD description set more accurately characterizes the OOD distributions in the deployment environment, OOD detection performance improves accordingly.

However, learning generalizable OOD knowledge from limited online test samples presents significant challenges due to the complexity and diversity of OOD distributions in unknown environments. Moreover, the risk of catastrophic forgetting when learning from incremental data further complicates the development of such an evolvable OOD detector. These challenges motivate our key research question: \textit{How can we perform optimization on discrete textual knowledge to learn generalizable OOD detection capabilities online?}

To learn generalizable OOD descriptions from online test samples, we propose a semantic-induced optimization algorithm that instantiates the principles of automatic differentiation via text~\citep{textgrad}. Unlike traditional methods that treat descriptions as static labels, we view them as optimizable unstructured variables within the OOD detection computation graph. Specifically, for each encountered test sample, we compute cosine similarity scores using the CLIP model. These scores serve as a loss signal, indicating how well the current descriptions fit the observed data. As shown in Fig.~\ref{fig1}(c), we construct \textit{description-score pairs} that function as semantic gradients: they provide the directional feedback needed to reduce the semantic gap. The LLM acts as an optimizer and analyzes these pairs via in-context learning to infer an optimization step that generates refined descriptions (e.g., updating \textit{{wildlife}} to \textit{{lion}} based on score feedback) and maximizes semantic alignment. In this way, we leverage the LLM’s reasoning capabilities to backpropagate textual feedback, iteratively descending towards the optimal description set.

Moreover, unlike traditional test-time optimization methods that update model parameters (risking catastrophic forgetting), our approach optimizes the knowledge representation while keeping the model frozen. This textual gradient descent mechanism stores newly acquired knowledge in textual form and incrementally updates the OOD description set. This helps mitigate the risk of forgetting previously learned information, without negatively impacting the model's classification performance. Additionally, the textual representation of OOD descriptions offers strong interpretability and transferability, further enhancing the effectiveness and reliability of our OOD detection framework.
The contributions of this paper are summarized as follows:

\begin{itemize} \item We identify a critical limitation in existing OOD detection frameworks: detectors with fixed knowledge struggle to generalize effectively. To address this, we introduce a novel framework that treats OOD descriptions as learnable textual variables, enabling continuous adaptation to unknown environments.

\item We introduce a semantic-induced optimization algorithm for test-time learning. By utilizing description-score pairs as textual gradients, we leverage LLMs to backpropagate semantic feedback from CLIP scores, iteratively refining OOD knowledge.

\item Our method achieves competitive OOD detection performance across multiple large-scale benchmarks. On matched ImageNet-1K test streams, evolving the description set reduces average FPR95 from 30.95\% to 16.55\% compared with keeping it fixed, demonstrating the value of textual optimization during testing.

\end{itemize}

\section{Related Work}
\label{sec:related_work}
We review OOD detection, vision-language approaches, and test-time adaptation, focusing on how these methods represent and update OOD knowledge.

\textit{\textbf{Out-of-distribution Detection.}}
Early OOD detectors distinguish unknown inputs through predictive confidence or feature-space statistics. Maximum softmax probability \citep{MSP} provides a simple confidence baseline; ODIN \citep{ODIN} combines temperature scaling with input perturbations. Other approaches use Mahalanobis distance \citep{mahala}, energy scores \citep{energy}, gradient information \citep{grad}, or nearest-neighbor distances \citep{KNN}. Another line of work incorporates information about outliers: OE \citep{oe} uses auxiliary outlier data during training, POEM \citep{POEM} mines informative outliers, and WOOD \citep{wood} uses unlabeled wild data to model the test environment. These approaches differ in their access to auxiliary data and their assumptions about unknown inputs. Our work studies how OOD knowledge can instead be accumulated from a test stream as textual descriptions, while keeping the underlying models frozen.

\textit{\textbf{OOD Detection with Pre-trained Vision-Language Models.}}
Vision-language models enable OOD detection by matching images with text. MCM \citep{MCM} derives a detection score from matches to known class names. ZOC \citep{zoc} trains an image-conditioned text generator using auxiliary data, while CLIPN \citep{clipn} learns to express the absence of a concept. ID-like \citep{id-like} investigates prompt learning for few-shot OOD detection. Negative-label methods extend the textual space beyond known classes: NegLabel \citep{Neglabel} selects negative labels using their semantic separation from ID labels, whereas EOE \citep{eoe} prompts an LLM to envision potential outlier categories. Recent work further improves the construction and use of textual concepts. CMA \citep{lee2025cma} introduces neutral textual concepts to relate test images and ID labels. NegRefine \citep{ansari2025negrefine} refines negative labels and accounts for images matching multiple concepts, addressing semantic overlap and ambiguity when matching images with text. These developments motivate examining not only which descriptions are included, but also how they can be revised as test data arrive.

\textit{\textbf{Test-Time Adaptation and Online OOD Detection.}}
Source-free domain adaptation transfers source models to unlabeled target data through hypothesis transfer \citep{source_free_da_1}, combined hypothesis and labeling transfer \citep{source_free_da_2}, or adaptation across differing label spaces \citep{source_free_da_3}. At test time, TPT \citep{TPT} optimizes prompts through entropy minimization, while AUTO \citep{AUTO} mines pseudo-ID and pseudo-OOD samples for online optimization. Other methods preserve the backbone and adapt their decision state using test history. CLIPScope \citep{fu2025clipscope} accumulates prediction statistics for Bayesian scoring; OODD \citep{yang2025oodd} maintains a dynamic dictionary of representative OOD features; AdaNeg \citep{zhang2024adaneg} constructs negative proxies from cached test features; and CoEvo \citep{tang2026coevo} jointly adapts textual and visual proxies through evolving caches. These methods demonstrate the value of test-time adaptation, but their evolving states are primarily prompts, statistics, feature representations, or proxy caches. In contrast, we treat human-readable OOD descriptions as persistent optimization variables. Feedback from CLIP description-score pairs guides an LLM to refine these descriptions, and the selected knowledge accumulates across the test stream while both CLIP and the LLM remain frozen. The resulting description set forms an inspectable semantic memory that directly participates in OOD scoring.

\section{Preliminary}
\label{sec:preliminary}

\textit{\textbf{Contrastive Language-Image Pre-training (CLIP).}}
We define the backbone of our system using a pre-trained CLIP-like model $f$, which serves as the foundational computation graph for feature extraction. It consists of an image encoder $f^{img}:x\rightarrow\mathbb{R}^d$ and a text encoder $f^{text}:y \rightarrow\mathbb{R}^d$, mapping image $x$ and text $y$ into a shared feature space.
For any input image $x$, the system computes a similarity score with a textual variable $y$:
\begin{equation}\label{eq_2}
s(x,y)=sim(f^{img}(x),f^{text}(t(y))),
\end{equation}
where $sim(\cdot,\cdot)$ denotes the cosine similarity, and $t(y)$ represents the text prompt (e.g., `a photo of the $\{y\}$') wrapping the label variable $y$.
Let $\mathcal X$ be the image space and $\mathcal{Y}_{id}=\{y_1,...,y_K\}$ be the ID label space. Here, $\mathcal{Y}_{id}$ acts as a set of fixed textual variables, e.g., $\mathcal{Y}_{id}=\{\text{cat, husky dog, ..., bird}\}$, where $K$ is the number of ID classes.

\textit{\textbf{Zero-shot OOD Detection.}}
We can construct a multi-class classifier in a zero-shot manner. For an input sample $x$, the predicted probability $p_k$ for label $y_k$ is derived from the forward pass of the model:
\begin{equation}
p_k(x;\mathcal{Y}_{id},f)=\frac{e^{s(x,y_k)/\tau}}{\sum_{i=1}^{K}e^{s(x,y_i)/\tau}},
\end{equation}
where $y_k\in \mathcal{Y}_{id}$, and $\tau$ is the temperature parameter.
In the open-world setting, the model encounters data drawn i.i.d. from an unknown test distribution $\mathcal{P}_{test}$ at test-time, defined as:
\begin{equation}
\mathcal{P}_{test}=(1-\pi_{ood})\mathcal{P}_{id} +\pi_{ood}\mathcal{P}_{ood},
\end{equation}
where $\mathcal{P}_{id}$ and $\mathcal{P}_{ood}$ represent the marginal ID and OOD distributions on $\mathcal{X}$, and $\pi_{ood}\in [0,1)$ is the unknown OOD fraction.
The zero-shot OOD detection task is framed as constructing a binary classifier $G(x)$:
\begin{equation}
G(x) = \text{ID} \cdot \mathbf{1}\{ S(x, f) \geq \gamma \} + \text{OOD} \cdot \mathbf{1}\{ S(x, f) < \gamma \},
\end{equation}
where $S(x,f)$ is the scoring function and $\gamma$ is an operating threshold fixed before inference. In deployment, $\gamma$ can be calibrated using held-out ID data to meet a desired ID acceptance rate, without access to OOD test samples or labels. Our benchmark results are reported using AUROC and FPR95, which are obtained by sweeping the detection score rather than selecting a deployment value of $\gamma$; ground-truth labels are used only for post-hoc metric computation.
Critically, traditional zero-shot detectors rely on a static computation graph where the textual knowledge remains fixed during inference. This prevents the system from adapting to the unstructured and unpredictable nature of OOD data. To address this limitation, we propose an evolvable framework that treats OOD detection as a test-time optimization problem, enabling the system to continuously update its textual variables based on feedback from the test environment.

\begin{figure}[!t]
    \centering
    \includegraphics[width=1\textwidth]{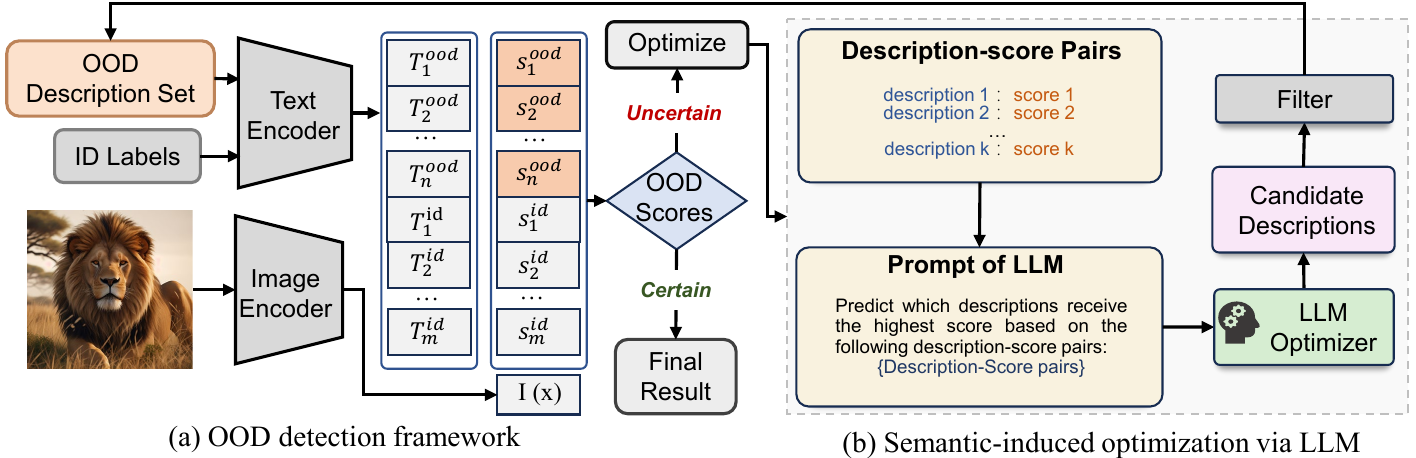}
    \caption{
\textbf{Illustration of the Evolvable OOD Detection Framework.}
(a) The model uses an ID label set and an OOD description set processed by a text encoder to create a zero-shot OOD detector. During inference, an input image is encoded into visual features, and cosine similarities between visual and textual features yield the OOD score. If the OOD score is uncertain, the description set is optimized to improve detection. (b) The LLM acts as an optimizer, prompted with description-score pairs (textual gradients) from the current OOD description set. It iteratively backpropagates semantic feedback to add new descriptions to the OOD set, thereby enhancing the model’s detection ability.
    }
    \label{fig2}
\end{figure}

\section{Method}
\label{sec:method}
In this section, we propose an evolving OOD detector that continuously improves its performance during the testing phase. We first present our evolvable OOD detection framework, which accumulates generalized OOD knowledge from streaming test data. We then introduce our semantic-induced optimization algorithm that leverages LLMs to perform automatic differentiation via text. Finally, we detail our implementation details.

\subsection{Evolvable OOD Detection}
\textit{\textbf{OOD Detection with Textual Description.} }
Recent research \citep{eoe, Neglabel} has focused on developing OOD detectors for vision-language models using OOD textual descriptions. Building on this, we employ an OOD description set that exhibits low similarity to ID data to capture OOD samples. As illustrated in Fig.~\ref{fig2}(a), we use an OOD description set containing descriptions $\mathcal{Y}^-$ that are semantically distinct from the ID labels $\mathcal{Y}_{id}$, where $\mathcal{Y}^{-}\cap \mathcal{Y}_{id}= \emptyset$. For any input image, we compute the scores $S(x)$ by comparing the cosine similarity scores between the image and ID labels versus the image and OOD description set, which can be formulated as follows:
\begin{equation}\label{eq:ood_scores}
S(x,f_{\mathcal{Y}^{-}})= \max_{y\in\mathcal{Y}_{id}} s(x,y) -\max_{y\in\mathcal{Y}^{-}} s(x,y),
\end{equation}
where $s(x,y)$ is the similarity score between the input image $x$ and the label $y$, as defined in Eq.~\ref{eq_2}.
However, performance is constrained by limited prior information about unknown OOD scenarios, and establishing a generalized OOD description set within the vast label space remains challenging.

\textit{\textbf{Evolving from Uncertain Test Samples.}} To address these challenges, we design an evolvable OOD detector that learns from the environment and updates its OOD description set after deployment. Let $\mathcal{D}_{test} = \{x_1, x_2, \dots, x_n\}$ represent a stream of test samples drawn i.i.d. from the test distribution $\mathcal{P}_{\text{test}}$. The index $t$ identifies the incoming image $x_t$, while $\mathcal{Y}^{-}_{t}$ and $n_t$ denote the description set and the cumulative number of append operations before processing $x_t$. Initially, $n_1=0$. The sample index advances with every image. The counter advances only when the detector appends a description, in which case $n_{t+1}=n_t+1$. Otherwise, $n_{t+1}=n_t$. At test step $t$, the current description set $\mathcal{Y}^{-}_{t}$ yields the score $s_t = S(x_t,f_{\mathcal{Y}^{-}_{t}})$, where a larger score indicates stronger relative alignment with ID labels. To select potentially informative samples for description optimization, we use an adaptive score interval $s_{\mathrm{ood}}(n_t) < s_t < s_{\mathrm{id}}(n_t)$. The lower and upper bounds are defined in Eq.~\ref{eq:id_sim}. This interval serves as a heuristic for selecting uncertain samples for optimization. It is distinct from the decision threshold $\gamma$ used for ID/OOD classification in Section~\ref{sec:preliminary}. Samples outside the interval, including those exactly on either boundary, retain their scores from the current detector without triggering optimization.
In this scenario, we optimize the OOD description set $\mathcal{Y}^-$ to achieve lower scores. We formulate this process as a computation graph where the OOD description set serves as a learnable textual variable. The optimization objective is:
\begin{equation}
    \min_{\mathcal{Y}^{-}} \, S(x_t,f_{\mathcal{Y}^{-}}) \quad \text{s.t.} \quad \mathcal{Y}^{-} \cap \mathcal{Y}_{id} = \emptyset.
\end{equation}
However, optimizing this unstructured textual variable from online data presents significant challenges, as standard numerical gradients cannot be computed for discrete text. To address this, we introduce a semantic-induced optimization method that treats the description-score pairs as textual gradients, allowing us to backpropagate semantic feedback directly to the textual variables.

\subsection{Semantic-induced Optimization}
LLMs demonstrate excellent semantic understanding and analytical capabilities. Leveraging these capabilities, we propose a semantic-induced optimization method that functions as Textual Gradient Descent. Instead of numerical differentiation, we utilize LLMs to perform automatic differentiation via text. As shown in Fig.~\ref{fig2}(b), we treat the CLIP similarity scores as the evaluation signal and the description-score pairs as the gradient feedback. The LLM acts as the optimizer, applying this feedback to update the OOD descriptions iteratively, effectively minimizing the semantic gap between the variables and the test distribution.
Formally, at each time step $t$, the optimizer step generates an output $y_{new}$ that maximizes the cosine similarity between $y_{new}$ and the input $x_t$:
\begin{equation}\label{eq:sim}
\max_{y_{new}} s(x_t, y_{new})
\end{equation}
We determine whether the optimized description belongs to the ID label set by computing the cosine similarity score:
\begin{equation}\label{eq:semantic_id_similarity}
\text{SIM}_{id}(y_{new})=\max_{y\in\mathcal{Y}_{id}}\operatorname{sim}\left(f^{text}(t(y_{new})),f^{text}(t(y))\right)
\end{equation}
When $\text{SIM}_{id}(y_{new})<\alpha$, we consider $y_{new}\not\in \mathcal{Y}_{id}$. Then, the OOD description set is updated as:
\begin{equation}
\mathcal{Y}^{-}_{t+1}=\mathcal{Y}^{-}_{t}\cup\{y_{new}\}.
\end{equation}
To effectively leverage LLMs for optimization, we construct well-defined prompts using description-score pairs that represent the affinity of the current OOD description set on test samples.

\textit{\textbf{Description-Score Pairs as Textual Gradients.}}
This component serves as the carrier of textual gradients. It comprises a set of OOD descriptions associated with their corresponding cosine similarity scores (loss signals). Before constructing the prompt, we normalize the cosine similarities over the current description-score history while preserving their ordering; the normalized values serve as feedback to the LLM. Analogous to numerical gradients indicating the direction of steepest ascent, these description-score pairs provide the semantic direction for the LLM optimizer. They explicitly critique the current state of the textual variable, guiding the backpropagation process to generate refined descriptions that better align with the image content. We prompt the LLM using the top-k description-score pairs, arranged in ascending order based on their similarity scores.

\begin{figure}[!t]
\centering
\includegraphics[width=1\textwidth]{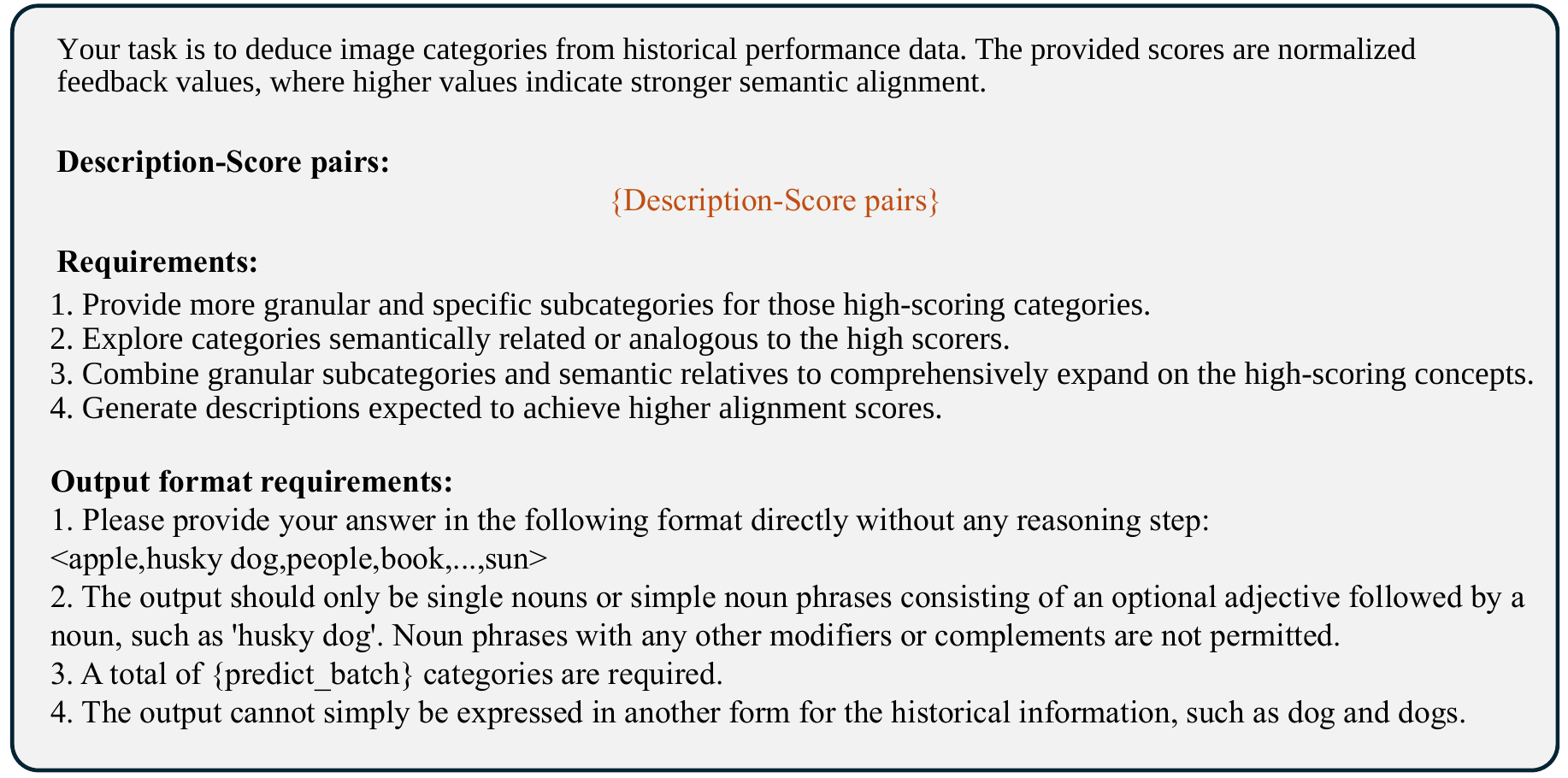}
\caption{
\textbf{LLM prompt for semantic-induced optimization.} The prompt consists of three parts: the optimization objective, the description-score pairs (acting as textual gradients), and the specific format constraints (regularization).
}
\label{LLM_prompt}
\end{figure}

\textit{\textbf{Prompt for Problem Description.}}
The problem description prompt offers a textual formulation of the optimization task, specifying both the objective function and the solution constraints, which remain constant across all iterations. The LLM is directed to reason over the given OOD descriptions and their associated cosine similarity scores, with the goal of inferring a sequence of descriptions that maximizes the overall score. To guarantee that the generated outputs are meaningful, we add optimization constraints written in natural language, serving as regularization terms. These terms discourage the production of irrelevant outputs (e.g., overly abstract concepts) and help the model avoid local optima (e.g., minor variations within the same category, such as "cat" and "cats"). These regularization components are smoothly incorporated into the LLM prompt, steering it toward generating semantically rich and diverse textual descriptions. To effectively leverage Large Language Models for this task, we construct the prompt using description-score pairs that capture the affinity between the current OOD description set and test samples. As illustrated in Figure~\ref{LLM_prompt}, the specific prompt structure explicitly specifies these optimization objectives and constraints, enabling the LLM to generate optimized descriptions $y_{new}$ through in-context learning based on the provided semantic gradients.

\subsection{Implementation}
This section details the technical aspects of our implementation process. We describe our framework's iteration optimization strategy and batch strategy during optimization. Additionally, we present adaptive outlier filter strategy to enhance the optimization efficiency. The pseudo-code of our OOD detection framework is presented in Algorithm ~\ref{pseudo}.

\textit{\textbf{Iterative Optimization.}}
For each test sample, we employ a multi-step iterative strategy to optimize the textual description. Specifically, for a test sample $x_t$, we first instruct the LLM to generate candidate descriptions based on current textual gradients (description-score pairs). Before scoring, the generated outputs are screened against the requested format, and empty, malformed, duplicate, or semantically redundant descriptions are discarded. We compute the cosine similarity scores of the remaining valid candidates with $x_t$ and update the gradients accordingly. If no valid candidates are obtained, we skip that iteration without changing the description-score history. These updated pairs are then fed back into the LLM in the subsequent iteration, guiding it to further optimize the textual descriptions.
Through multiple iterations, we select the OOD description with the highest similarity score to the image $x_t$ as the optimized OOD description $y_{new}$. If no new description is eligible for addition after optimization, the OOD description set remains unchanged. This iterative feedback mechanism enables the LLM to progressively refine descriptions toward optimal solutions. Each step leverages prior solutions as input, facilitating continuous improvement through systematic generation and evaluation.

\textit{\textbf{Batch Strategy.}}
During the optimization process, the generated OOD descriptions may converge to local optima. To enhance stability and efficiency, we prompt the LLM to generate multiple candidate descriptions simultaneously, enabling optimization along multiple trajectories at each step.

\textit{\textbf{Adaptive Outlier Filter.}}
We begin with a broad score interval and narrow it as descriptions are appended, concentrating subsequent optimization on a smaller range of scores. The schedule is controlled by the cumulative append count $n_t$ rather than the number of processed test samples. Specifically, the selection bounds are
\begin{equation}\label{eq:id_sim}
s_{\mathrm{ood}}(n_t) = c\left(1 + e^{-n_t/T}\right), \qquad
s_{\mathrm{id}}(n_t) = c\left(1 - e^{-n_t/T}\right),
\end{equation}
where $c<0$ is the interval center and $T>0$ controls its contraction rate with respect to append operations. These constraints ensure $s_{\mathrm{ood}}(n_t)<s_{\mathrm{id}}(n_t)$. The interval is initially $(2c,0)$ and has width $-2c\,e^{-n_t/T}$, which decreases toward zero as $n_t$ grows. A larger $T$ produces slower contraction. The implementation also supports a common additive offset for both bounds; this offset is set to zero in the reported setting of Eq.~\ref{eq:id_sim}.

The counter increases by one only when the selected description passes the ID-similarity filter and an append operation is performed, giving $n_{t+1}=n_t+1$. If optimization is not triggered or the selected description is rejected, $n_{t+1}=n_t$ and the description set is retained. Thus, processing additional test samples without an append does not shrink the selection interval. After an append, the current sample is rescored using the updated description set; the incremented count determines the bounds used for the next test sample.

\begin{algorithm}[!t]
\caption{Evolvable OOD Detector}
\label{pseudo}
\textbf{Input:} Test sample $x_t$, description set $\mathcal{Y}^{-}_{t}$, append count $n_t$ (initially $n_1=0$), parameters $c<0$ and $T>0$\\
\textbf{Output:} Detection score $s_t$, description set $\mathcal{Y}^{-}_{t+1}$, append count $n_{t+1}$\\
Initialize $\mathcal{Y}^{-}_{t+1}\leftarrow\mathcal{Y}^{-}_{t}$ and $n_{t+1}\leftarrow n_t$;\\
Calculate score $s_t$ using $\mathcal{Y}^{-}_{t}$ by Eq.~\ref{eq:ood_scores};\\
Calculate $s_{\mathrm{ood}}(n_t)$ and $s_{\mathrm{id}}(n_t)$ by Eq.~\ref{eq:id_sim};\\
\If{$s_{\mathrm{ood}}(n_t) < s_t < s_{\mathrm{id}}(n_t)$}{
    Initialize candidate set $A=\{\}$;\\
    Compute cosine similarity scores between $x_t$ and each description $y^{-}$ in $\mathcal{Y}^{-}_{t}$;\\
    Construct sorted description-score pairs $D$ in ascending cosine similarity score order;\\
    \For{$i \leftarrow 1$ \KwTo $I$}{
        Construct prompt $P$ using top-k pairs in $D$;\\
        Generate new candidate descriptions $y_{new}$ using LLM with prompt $P$, and add to $A$;\\
        Evaluate similarity scores for $y_{new}$ and update $D$;
    }
    Select description from $A$ with highest similarity score;\\
    Calculate $\text{SIM}_{id}$ by Eq.~\ref{eq:semantic_id_similarity};\\
    \If{$\text{SIM}_{id} < \alpha$}{
        Append the selected description to obtain $\mathcal{Y}^-_{t+1}$;\\
        Set $n_{t+1}\leftarrow n_t+1$;\\
        Recalculate score $s_t$ using $\mathcal{Y}^-_{t+1}$ by Eq.~\ref{eq:ood_scores};
    }
}
\end{algorithm}

\section{Experiments}\label{experiments}
In this section, we comprehensively evaluate our proposed framework. We first describe the experimental setup, followed by a presentation of main results on three benchmarks: Far OOD, Near OOD, and Fine-grained OOD detection. We also provide a qualitative visualization analysis. Finally, we conduct extensive ablation studies to validate the effectiveness of each component, the system's efficiency, and its adaptability to dynamic environments.

\subsection{Experimental Setup}

\textbf{Datasets.} We comprehensively evaluate our method across three distinct OOD detection benchmarks covering far, near, and fine-grained distribution shifts.
\textit{1) Far OOD Detection:} Following standard protocols \citep{eoe,Neglabel}, we use \textcolor{deepgray}{\textit{ImageNet-1K}} \citep{imagenet} as the in-distribution (ID) dataset. For OOD test datasets, we employ four diverse natural image datasets: \textcolor{deepgray}{\textit{iNaturalist}} \citep{inaturalist} (fine-grained species), \textcolor{deepgray}{\textit{Textures (DTD)}} \citep{texture} (surface patterns), \textcolor{deepgray}{\textit{Places365}} \citep{place} (scene categories), and \textcolor{deepgray}{\textit{SUN}} \citep{SUN} (scene recognition).
\textit{2) Near OOD Detection:} To assess performance on semantically similar shifts, we adopt the \textcolor{deepgray}{\textit{ImageNet-10}} (ID) and \textcolor{deepgray}{\textit{ImageNet-20}} (OOD) benchmark \citep{MCM}. These are non-overlapping subsets of ImageNet-1K containing high-resolution images with high semantic proximity (e.g., differentiating specific dog breeds from wolves).
\textit{3) Fine-grained OOD Detection:} We utilize \textcolor{deepgray}{\textit{Food-101}} \citep{food101} and \textcolor{deepgray}{\textit{Oxford-IIIT Pet}} \citep{oxford3pet}. We randomly partition each dataset into disjoint ID and OOD splits (Food-50/Food-51 and Oxford-Pet-18/Oxford-Pet-19) to evaluate detection capability within specific domains.

\textbf{Evaluation Metrics.} We report two standard metrics: the False Positive Rate of OOD samples when the True Positive Rate of ID samples is 95\% (\textcolor{deepgray}{\textit{FPR95}}), and the Area Under the Receiver Operating Characteristic curve (\textcolor{deepgray}{\textit{AUROC}}) \citep{ODIN}.

\textbf{Compared Methods.} Our comparisons cover confidence- and distance-based detectors, methods that learn OOD-aware representations, and approaches that exploit textual semantics or test-time information. Representative conventional baselines include MSP, ODIN, Energy, Mahalanobis, and KNN~\citep{MSP,ODIN,energy,mahala,KNN}. In Table~\ref{tab:Imagenet-1K_std}, Energy denotes the fine-tuned setting reported in prior benchmarks, whereas Energy (CLIP) applies the same post-hoc energy score to CLIP outputs. Text-based approaches leverage ID class names, negative labels, or neutral prompts to assess compatibility between images and text, including MCM, NegLabel, EOE, NegRefine, and CMA~\citep{MCM,Neglabel,eoe,ansari2025negrefine,lee2025cma}. We also include methods that incorporate information accumulated during testing: CLIPScope~\citep{fu2025clipscope} uses historical predictions in Bayesian scoring, while OODD~\citep{yang2025oodd} maintains a dynamic feature dictionary to calibrate detection scores. TPT~\citep{TPT} adapts prompts through entropy minimization.

\textbf{Implementation Details.} Our framework employs the pre-trained CLIP \citep{CLIP} with a ViT-B/16 image encoder and a masked self-attention Transformer text encoder. We use \textit{Gemma 2 9B} \citep{gemma2} as the LLM optimizer with a temperature of 0.7. In all main experiments, we use random initialization. The LLM generates diverse words or short phrases, from which we retain 200 descriptions whose maximum similarity to any ID label is below the ID-similarity threshold $\alpha=0.9$. The same threshold is applied when filtering descriptions generated during online optimization. At each iteration, the prompt includes the top $k=10$ description-score pairs, and the LLM generates 10 candidate descriptions. We perform five optimization iterations at each triggered step. For the Adaptive Outlier Filter, we set the interval center $c = -0.05$ and the contraction parameter $T = 300$, with the schedule indexed by the cumulative number of description append operations. Unless otherwise specified, experiments are conducted on a single NVIDIA GeForce RTX 3090 GPU with Python 3.8. We evaluate our method over five independent runs and report the mean and standard deviation in Table~\ref{tab:Imagenet-1K_std}.

\subsection{Experimental Results and Analysis}

\begin{table}[!htbp]
\centering
\caption{Comparison of OOD detection performance with ImageNet-1K as the ID dataset. Higher AUROC and lower FPR95 indicate better performance. All results are reported in percentages, with Average computed across the four OOD datasets. The best results for each metric and dataset are shown in \textbf{bold}.}
\label{tab:Imagenet-1K_std}
\fontsize{10}{12.0}\selectfont
\renewcommand{\arraystretch}{1.0}
\setlength{\tabcolsep}{3pt}
\begin{tabular*}{\textwidth}{@{\extracolsep{\fill}}lccccc@{}}
\toprule
\textbf{Method} & iNaturalist & SUN & Places365 & Textures & \textbf{Average} \\
\midrule
\multicolumn{6}{c}{\textit{AUROC ($\uparrow$)}} \\
\addlinespace[2pt]
MSP  \citep{MSP} & 87.44 & 79.73 & 79.67 & 79.69 & 81.63 \\
ODIN  \citep{ODIN} & 94.65 & 87.17 & 85.54 & 87.85 & 88.80 \\
Energy \citep{energy} & 95.33 & 92.66 & 91.41 & 86.76 & 91.54 \\
GradNorm  \citep{grad} & 72.56 & 72.86 & 73.70 & 70.26 & 72.35 \\
ViM \citep{vim} & 93.16 & 87.19 & 83.75 & 87.18 & 87.82 \\
KNN  \citep{KNN} & 94.52 & 92.67 & 91.02 & 85.67 & 90.97 \\
VOS    \citep{vos} & 94.62 & 92.57 & 91.23 & 86.33 & 91.19 \\
NPOS     \citep{npos} & 96.19 & 90.44 & 89.44 & 88.80 & 91.22 \\
CLIPN \citep{clipn} & 95.27 & 93.93 & 92.28 & 90.93 & 93.10 \\
Textual OE \citep{textualoe} & 94.74 & 87.34 & 83.71 & 77.76 & 85.89 \\
Mahalanobis \citep{mahala} & 55.89 & 59.94 & 65.96 & 64.23 & 61.51 \\
Energy (CLIP) \citep{energy} & 85.09 & 84.24 & 83.38 & 65.56 & 79.57 \\
ZOC \citep{zoc} & 86.09 & 81.20 & 83.39 & 76.46 & 81.79 \\
MCM \citep{MCM} & 94.59 & 92.25 & 90.31 & 86.12 & 90.82 \\
NegLabel \citep{Neglabel} & 99.49 & 95.49 & 91.64 & 90.22 & 94.21 \\
EOE \citep{eoe} & 95.95 & 96.18 & 92.98 & 86.95 & 93.02 \\
NegRefine \citep{ansari2025negrefine} & 99.60 & 95.01 & 90.80 & 91.95 & 94.34 \\
CLIPScope \citep{fu2025clipscope} & 99.51 & 96.25 & 91.75 & 86.08 & 93.40 \\
OODD \citep{yang2025oodd} & 98.28 & 89.89 & 77.73 & 91.46 & 89.34 \\
CMA \citep{lee2025cma} & 96.32 & 93.17 & 90.72 & 86.59 & 91.70 \\
TPT \citep{TPT} & 86.05 & 86.09 & 84.52 & 81.21 & 84.47 \\
\midrule
Ours & \textbf{99.78$\pm$0.03} & \textbf{98.64$\pm$0.12} & \textbf{94.84$\pm$0.18} & \textbf{92.41$\pm$0.17} & \textbf{96.42$\pm$0.09} \\
\midrule
\multicolumn{6}{c}{\textit{FPR95 ($\downarrow$)}} \\
\addlinespace[2pt]
MSP  \citep{MSP} & 58.36 & 73.72 & 74.41 & 71.93 & 69.61 \\
ODIN  \citep{ODIN} & 30.22 & 54.04 & 55.06 & 51.67 & 47.75 \\
Energy \citep{energy} & 26.12 & 35.97 & 39.87 & 57.61 & 39.89 \\
GradNorm  \citep{grad} & 81.50 & 82.00 & 80.41 & 79.36 & 80.82 \\
ViM \citep{vim} & 32.19 & 54.01 & 60.67 & 53.94 & 50.20 \\
KNN  \citep{KNN} & 29.17 & 35.62 & 39.61 & 64.35 & 42.19 \\
VOS    \citep{vos} & 28.99 & 36.88 & 38.39 & 61.02 & 41.32 \\
NPOS     \citep{npos} & 16.58 & 43.77 & 45.27 & 46.12 & 37.94 \\
CLIPN \citep{clipn} & 23.94 & 26.17 & 33.45 & 40.83 & 31.10 \\
Textual OE \citep{textualoe} & 29.61 & 57.12 & 66.82 & 79.29 & 58.21 \\
Mahalanobis \citep{mahala} & 99.33 & 99.41 & 98.54 & 98.46 & 98.94 \\
Energy (CLIP) \citep{energy} & 81.08 & 79.02 & 75.08 & 93.65 & 82.21 \\
ZOC \citep{zoc} & 87.30 & 81.51 & 73.06 & 98.90 & 85.19 \\
MCM \citep{MCM} & 32.20 & 38.80 & 46.20 & 58.50 & 43.93 \\
NegLabel \citep{Neglabel} & 1.91 & 20.53 & 35.59 & 43.56 & 25.40 \\
EOE \citep{eoe} & 19.55 & 18.35 & 28.65 & 53.85 & 30.10 \\
NegRefine \citep{ansari2025negrefine} & \textbf{1.35} & 22.55 & 38.00 & 31.60 & 23.38 \\
CLIPScope \citep{fu2025clipscope} & 2.05 & 16.85 & 37.05 & 59.35 & 28.83 \\
OODD \citep{yang2025oodd} & 7.85 & 39.40 & 66.00 & 36.85 & 37.53 \\
CMA \citep{lee2025cma} & 21.05 & 34.50 & 41.65 & 58.15 & 38.84 \\
TPT \citep{TPT} & 60.20 & 61.55 & 61.15 & 70.40 & 63.33 \\
\midrule
Ours & 2.55$\pm$0.19 & \textbf{6.24$\pm$0.93} & \textbf{22.25$\pm$0.81} & \textbf{29.41$\pm$0.75} & \textbf{15.11$\pm$0.43} \\
\bottomrule
\end{tabular*}
\end{table}

\textit{\textbf{Far OOD Detection Results.}}
Table~\ref{tab:Imagenet-1K_std} summarizes detection performance on the four far-OOD datasets. Among the compared methods, our approach achieves the highest average AUROC of 96.42\% and the lowest average FPR95 of 15.11\%. It obtains the highest AUROC on all four datasets and the lowest FPR95 on SUN, Places365, and Textures, while NegRefine achieves the lowest FPR95 on iNaturalist. These results demonstrate the consistent overall advantage of our approach across diverse OOD domains.

These results suggest that adapting textual descriptions during testing provides useful complementary OOD information, with the observed gains varying across datasets.

\FloatBarrier
\begin{table}[!htbp]
\centering
\caption{Zero-shot \textbf{near} OOD detection results. All values are percentages. \textbf{Bold} indicates the best result in each metric column among the compared methods. GT OOD Labels denotes an oracle that supplies the detector with the actual class names of the OOD dataset as OOD textual labels. Because these labels are unavailable in the zero-shot setting, the oracle is shown only as a reference and is excluded from the comparison.}
\label{tab:near-ood_std}
\small
\setlength\tabcolsep{10pt}
\begin{tabular}{ccccc}
\toprule

\multirow{2}{*}{\textbf{Methods}} & \multicolumn{2}{c}{ImageNet-10  \textit{\textcolor{gray}{(ID)}}} & \multicolumn{2}{c}{ImageNet-20 \textit{\textcolor{gray}{(ID)}}}\\
&  \multicolumn{2}{c}{ImageNet-20 \textit{\textcolor{gray}{(OOD)}}}  & \multicolumn{2}{c}{ImageNet-10 \textit{\textcolor{gray}{(OOD)}}} \\

\cmidrule(rl){2-3}
\cmidrule(rl){4-5}
&\textbf{FPR95$\downarrow$} & \textbf{AUROC$\uparrow$}
&  \textbf{FPR95$\downarrow$} & \textbf{AUROC$\uparrow$}\\
\midrule
GT OOD Labels & 0.20 &  99.80 & 0.20 & 99.93\\
\midrule
CLIPN & 7.80 & 98.07  & 13.67 & 97.47 \\
Energy & 10.30 & 97.94 & 16.40 & 97.37 \\
MaxLogit & 9.70 & 98.09 & 14.00 & 97.81 \\
MCM & 5.00 & 98.71  & 17.40 & 97.87 \\
EOE & 4.20 & 99.09 & 13.93 & 98.10 \\
Ours & \textbf{1.65$\pm$ 0.51} & \textbf{99.54$\pm$ 0.12} & \textbf{1.00$\pm$ 0.36} & \textbf{99.65$\pm$ 0.12} \\
\bottomrule
\end{tabular}
\end{table}

\textit{\textbf{Our Method is Effective on the Near OOD Detection Benchmark.}}
Near OOD detection is particularly challenging due to semantic similarity \citep{near-ood}. As shown in Table~\ref{tab:near-ood_std}, our method reduces FPR95 by 2.55 percentage points relative to the strongest baseline for the \textcolor{deepgray}{\textit{ImageNet-10 (ID)}} vs. \textcolor{deepgray}{\textit{ImageNet-20 (OOD)}} setting, and by 12.67 percentage points in the reverse configuration. These results demonstrate the effectiveness of our approach in handling subtle semantic shifts.

\begin{table}[!htbp]
\centering
\caption{Zero-shot \textbf{fine-grained} OOD detection results. All values are percentages. \textbf{Bold} indicates the best result in each metric column among the compared methods. GT OOD Labels denotes an oracle that supplies the detector with the actual class names of the OOD dataset as OOD textual labels. Because these labels are unavailable in the zero-shot setting, the oracle is shown only as a reference and is excluded from the comparison.}
\label{tab:fine-grained_std}
\small
\setlength\tabcolsep{10pt}
\begin{tabular}{ccccc}
\toprule

\multirow{2}{*}{\textbf{Methods}} & \multicolumn{2}{c}{Food-50 \textit{\textcolor{gray}{(ID)}}} & \multicolumn{2}{c}{Oxford-Pet-18 \textit{\textcolor{gray}{(ID)}}}\\
&  \multicolumn{2}{c}{Food-51 \textit{\textcolor{gray}{(OOD)}}} & \multicolumn{2}{c}{Oxford-Pet-19 \textit{\textcolor{gray}{(OOD)}}} \\

\cmidrule(rl){2-3}
\cmidrule(rl){4-5}
&\textbf{FPR95$\downarrow$} & \textbf{AUROC$\uparrow$}
&  \textbf{FPR95$\downarrow$} & \textbf{AUROC$\uparrow$}\\
\midrule
GT OOD Labels & 11.34 &  97.79 & 29.17 & 95.58\\
\midrule
CLIPN & 43.33 & 88.89  & 53.90 & 86.92 \\
Energy & 44.95 & 89.97 & 68.51 & 88.34 \\
MaxLogit & 41.73 & 90.79 & 65.66 & 88.49 \\
MCM & 43.38 & 91.75  & 63.92 & 84.88 \\
EOE & 37.95 & 91.96 & 52.55 & \textbf{90.33} \\
Ours & \textbf{28.95$\pm$ 1.82} & \textbf{92.01$\pm$ 0.20} & \textbf{33.79$\pm$ 0.71} & 90.26$\pm$ 0.26\\
\bottomrule
\end{tabular}
\end{table}

\textit{\textbf{Our Method is Effective on the Fine-grained OOD Detection Benchmark.}}
Table~\ref{tab:fine-grained_std} presents results on the fine-grained OOD detection benchmark. Our method reduces FPR95 by 9.00 percentage points relative to the strongest baseline for the \textcolor{deepgray}{\textit{Food-50 (ID)}} vs. \textcolor{deepgray}{\textit{Food-51 (OOD)}} setting, and by 18.76 percentage points for the \textcolor{deepgray}{\textit{Oxford-Pet-18 (ID)}} vs. \textcolor{deepgray}{\textit{Oxford-Pet-19 (OOD)}} setting.

\begin{figure}[!htbp]
\centering
\includegraphics[width=\textwidth]{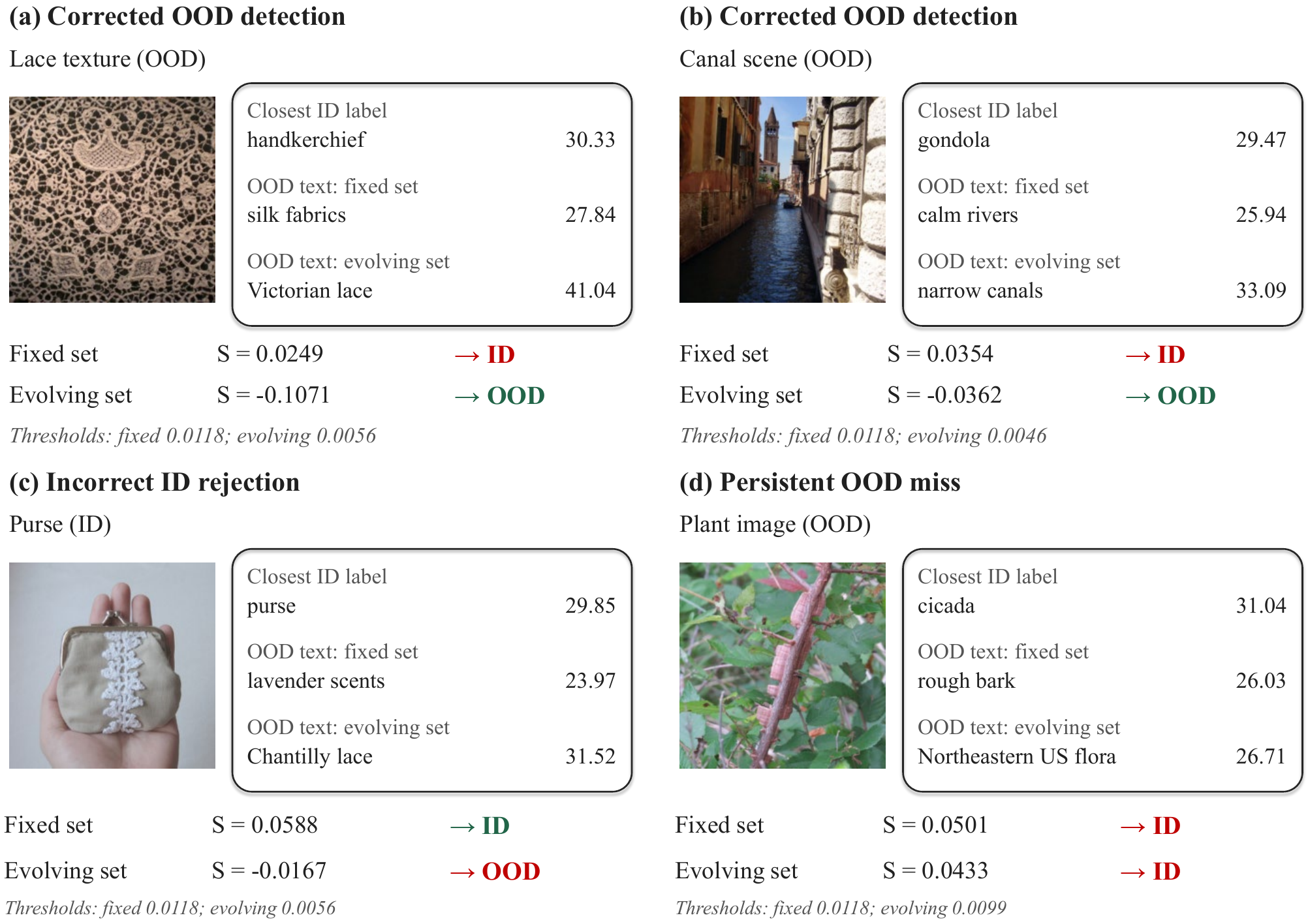}
\caption{Success and failure cases of textual evolution. Fixed and evolving denote the initial and current description sets. Boxes report the closest ID label and highest-scoring OOD description; cosine similarities are multiplied by 100, and lower $S$ indicates stronger OOD evidence. Green and red mark correct and incorrect decisions at each detector's post-hoc 95\% ID-TPR operating point, computed from ID scores solely for visualization and not used in description evolution.}
\label{fig:success_failure_cases}
\end{figure}

\textbf{Qualitative Analysis of Success and Failure Cases.}
Figure~\ref{fig:success_failure_cases} illustrates how accumulated descriptions improve detection and where errors remain. In Fig.~\ref{fig:success_failure_cases}(a), the learned description ``Victorian lace'' matches the lace texture more closely than ``silk fabrics,'' correcting the missed OOD prediction obtained with the fixed initial set. Similarly, ``narrow canals'' better matches the canal scene than ``calm rivers'' in Fig.~\ref{fig:success_failure_cases}(b), enabling correct OOD detection. Both descriptions were acquired from earlier samples and reused without an update on the displayed images, illustrating the benefit of retaining textual knowledge.

The failure cases reveal two conditions under which textual evolution remains insufficient. In Fig.~\ref{fig:success_failure_cases}(c), ``Chantilly lace'' matches the decoration of the ID purse rather than its object identity, leading to an incorrect rejection. In Fig.~\ref{fig:success_failure_cases}(d), the accumulated description ``Northeastern US flora'' remains less competitive than the closest ID label, ``cicada.'' The sample falls outside the update interval, leaving the error uncorrected. These examples highlight the distinction between semantic matching and ID/OOD discrimination, as well as the coverage limits of selective updating.

\FloatBarrier
\subsection{Ablation Studies and Analysis}

\begin{table}[!htbp]
    \centering
    \caption{Ablation Study of Different Components.}
    \label{tab:ablation}
    \small
    \setlength\tabcolsep{12pt}
    \begin{tabular}{lcc}
        \toprule
        \textbf{Method} & \textbf{FPR95} & \textbf{AUROC} \\
        \midrule
        Vanilla & 31.71 & 92.20 \\
        \midrule
        \multicolumn{3}{c}{\textit{Different Prompt Strategies}} \\
        Random sample & 31.51 & 92.33 \\
        Random pairs & 25.74 & 93.86 \\
        Without similarity scores & 15.70 & 96.24 \\
        \midrule
        \multicolumn{3}{c}{\textit{Different LLMs}} \\
        Llama 3.1 8B & 18.36 & 95.73 \\
        Qwen 2 7B & 22.17 & 94.81 \\
        \midrule
        Gemma 2 9B (Ours) & \textbf{15.17} & \textbf{96.29} \\
        \bottomrule
    \end{tabular}
\end{table}

We conduct comprehensive ablation studies to validate the contribution of each component, the sensitivity of hyperparameters, and the robustness of our framework.

\textbf{Effectiveness of Semantic-Induced Optimization.}
Table~\ref{tab:ablation} compares our method with three alternative prompt strategies. Randomly generating descriptions without image-specific feedback (\textit{Random sample}) yields results close to the vanilla detector. Compared with randomly selected description-score pairs (\textit{Random pairs}), selecting high-affinity pairs reduces FPR95 from 25.74\% to 15.17\% and increases AUROC from 93.86\% to 96.29\%.

To further investigate the contribution of numerical feedback, we retain the top-$k$ descriptions while removing their similarity scores. This leads to an increase of 0.53 percentage points in FPR95 and a decrease of 0.05 percentage points in AUROC. These results suggest two complementary roles for semantic feedback. High-affinity descriptions provide the primary semantic guidance for optimization, while numerical scores offer additional guidance for refining OOD descriptions.

Furthermore, to evaluate generalizability, we test different LLMs (Gemma 2 9B, Llama 3.1 8B, and Qwen 2 7B). Our method consistently outperforms baselines across all architectures (Table~\ref{tab:ablation}), demonstrating that the framework is model-agnostic.

\textbf{Comparison with Direct Visual Captioning.}
To investigate the benefits of iterative semantic optimization, we compare our method with a direct visual captioning baseline using LLaVA-1.5-7B~\citep{liu2024llava15}. For each uncertain image, LLaVA directly generates a textual description, which is incorporated into the OOD description set after ID similarity filtering. As shown in Table~\ref{tab:direct_captioning}, our method consistently outperforms direct visual captioning across all four datasets, improving average AUROC by 1.64 percentage points and reducing average FPR95 by 7.38 percentage points. This advantage may stem from the fact that direct visual captioning aims to describe image content, whereas our method iteratively refines fine-grained descriptions through similarity feedback to better distinguish OOD samples from ID categories.

\begin{table}[!htb]
\centering
\caption{Comparison of direct visual captioning (LLaVA) and iterative description refinement (Ours) across four OOD datasets with ImageNet-1K as the ID dataset.}
\label{tab:direct_captioning}
\small
\renewcommand{\arraystretch}{1.10}
\setlength{\tabcolsep}{3pt}
\begin{tabular*}{\linewidth}{@{\extracolsep{\fill}}lccccc@{}}
\toprule
\textbf{Method} & iNaturalist & SUN & Places365 & Textures & \textbf{Average} \\
\midrule
\multicolumn{6}{c}{\textit{AUROC (\%) $\uparrow$}} \\
\addlinespace[2pt]
LLaVA & 97.33 & 96.08 & 93.24 & 90.99 & 94.41 \\
Ours & \textbf{99.28} & \textbf{98.20} & \textbf{94.94} & \textbf{91.79} & \textbf{96.06} \\
\midrule
\multicolumn{6}{c}{\textit{FPR95 (\%) $\downarrow$}} \\
\addlinespace[2pt]
LLaVA & 10.60 & 16.40 & 28.60 & 40.10 & 23.93 \\
Ours & \textbf{2.85} & \textbf{8.75} & \textbf{22.60} & \textbf{32.00} & \textbf{16.55} \\
\bottomrule
\end{tabular*}
\end{table}

\begin{figure}[!htbp]
    \centering
    \includegraphics[width=1\textwidth]{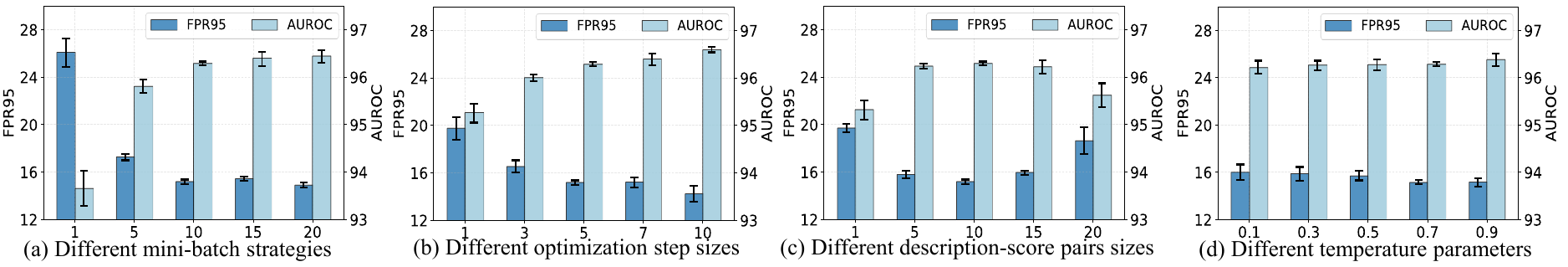}
    \caption{
\textbf{Ablation Study on Hyperparameters.}
(a) Different batch size strategies.
(b) Different optimization step sizes.
(c) Size of the top-k description-score pairs.
(d) Different temperature parameters of the LLM.
}
    \label{fig_ablation}
\end{figure}

\begin{table}[!htbp]
    \centering
    \caption{Ablation studies on initialization configurations. All rows use our method with different initial description sets. EOE denotes initialization using descriptions generated following EOE prompts; the remaining rows vary the size of the randomly initialized set. Results are reported as FPR95 (\%); lower values are better. \textbf{Bold} indicates the lowest FPR95 in each dataset column.}
    \label{tab:ablation_results}
    \small
    \setlength\tabcolsep{12pt}
    \begin{tabular}{lcc}
        \toprule
        \textbf{Initialization} & \textbf{Textures FPR95$\downarrow$} & \textbf{iNaturalist FPR95$\downarrow$} \\
        \midrule
        \multicolumn{3}{c}{\textit{Alternative Initialization}} \\
        EOE & 39.70 & 2.05 \\
        \midrule
        \multicolumn{3}{c}{\textit{Random Initialization: Different Set Sizes}} \\
        init length=20 & 35.00 & \textbf{1.50} \\
        init length=50 & 41.85 & 1.65 \\
        init length=200 & \textbf{29.47} & 2.58 \\
        init length=400 & 29.95 & 3.45 \\
        \bottomrule
    \end{tabular}
\end{table}

\textbf{Impact of Initialization Strategy.}
Since our method evolves from an initial description set, we evaluate different initialization configurations. In this ablation, we additionally consider initialization based on Envisioning Outlier Exposure (EOE) \citep{eoe}. EOE prompts an LLM to envision potential outlier categories that are visually similar to, but distinct from, the known ID categories. Following this prompting strategy, we use the same LLM as our online optimizer to generate category descriptions and form the initial OOD description set, which is subsequently updated by our online evolution procedure. We also vary the randomly initialized set size from 20 to 400. Table~\ref{tab:ablation_results} reports FPR95, for which lower values indicate better detection performance. Among the tested initial set sizes, 200 descriptions yield the lowest FPR95 on Textures (29.47\%), whereas 20 descriptions yield the lowest FPR95 on iNaturalist (1.50\%). Increasing the initial set size does not consistently improve performance on either dataset, indicating that the effect of initialization size depends on the OOD distribution.

\textbf{Hyperparameter Sensitivity.}
We analyze the impact of key hyperparameters in Fig.~\ref{fig_ablation}.
\textit{1) Batch \& Step Size (Fig.~\ref{fig_ablation}a, b):} A multi-step optimization with batch generation significantly outperforms single-step/single-generation approaches. We observe that performance saturates after a certain point, allowing us to balance accuracy and cost.
\textit{2) Context Length (Fig.~\ref{fig_ablation}c):} The number of description-score pairs provided to the LLM presents a trade-off; too few lack context, while too many introduce noise.
\textit{3) Temperature (Fig.~\ref{fig_ablation}d):} Higher temperatures encourage diverse description generation, leading to slight performance gains.

\textbf{Adaptive Outlier Filter and Efficiency Analysis.}
A critical contribution of our framework is the Adaptive Outlier Filter, designed to concentrate computational resources on uncertain samples. The filter defines a selection interval $(c - \phi_t, c + \phi_t)$ with half-width $\phi_t=-c\,e^{-n_t/T}>0$, where $n_t$ is the cumulative number of description append operations before test step $t$. This interval contracts only when a description is appended, following Eq.~\ref{eq:id_sim}.
Table~\ref{tab:filter_strategies} illustrates the trade-off between detection performance and the frequency of online optimization. Without filtering, all samples trigger optimization, yielding an FPR95 of 45.33\%. The adaptive filter with $T=400$ lowers FPR95 to 29.8\% while selecting 16.7\% of samples for optimization. The fixed filter achieves a lower FPR95 of 24.45\%, but selects 40\% of samples. Smaller values of $T$ further reduce the selected fraction at the cost of higher FPR95. Thus, the adaptive filter offers a way to control the frequency of online updates, rather than uniformly improving detection accuracy over fixed filtering.

\begin{table}[!htbp]
\centering
\caption{Ablation Study on Adaptive Outlier Filter.}
\label{tab:filter_strategies}
\small
\setlength\tabcolsep{12pt}
\begin{tabular}{lcc}
\toprule
\textbf{Strategy} & \textbf{FPR95 ($\downarrow$)} & \textbf{Selected Samples} \\
\midrule
\multicolumn{3}{c}{\textit{Different Filter Strategies}}\\
Without outlier filter & 45.33 & 100\% \\
Fixed outlier filter & 24.45 & 40\% \\
\midrule
\multicolumn{3}{c}{\textit{Different Hyperparameter $T$}}\\
Adaptive filter (T = 400) & 29.8 & 16.7\% \\
Adaptive filter (T = 200) & 30.75 & 9.8\% \\
Adaptive filter (T = 100) & 37.7 & 6.5\% \\
\bottomrule
\end{tabular}
\end{table}

Table~\ref{tab:measured_efficiency} reports the detection gains and latency of synchronous evolution relative to a fixed description set (evolution disabled). Each pair uses identical initialization and the same ordered stream of 2,000 ImageNet ID and 2,000 OOD images (seed 0; batch size 1). We retain $T=300$, five optimization iterations, and ten candidates per iteration. For this deployment study, CLIP ViT-B/16 uses one RTX 3090, while Gemma 2 9B is served independently using vLLM 0.8.2. Timing includes image loading, preprocessing, device transfer, scoring, and any online evolution; model loading and warmup are excluded.

\begin{table}[!htbp]
\centering
\caption{Detection performance and latency with online evolution disabled (Fixed) or enabled (Evolving). For Evolving, Trigger rate is the percentage of samples that invoke optimization; Overall, No trigger, and Triggered report mean latency over all samples, samples without optimization, and samples with optimization, respectively. Triggered latency includes optimization and final rescoring. Average is the arithmetic mean across the four datasets. Bold indicates the lower FPR95 in each row.}
\label{tab:measured_efficiency}
\small
\renewcommand{\arraystretch}{1.15}
\setlength{\tabcolsep}{3pt}
\begin{tabular*}{\linewidth}{@{\extracolsep{\fill}}lrrrrrr@{}}
\toprule
\multirow{2}{*}{Dataset} & \multicolumn{2}{c}{FPR95 (\%) $\downarrow$} & \multirow{2}{*}{\shortstack{Trigger\\rate (\%)}} & \multicolumn{3}{c}{Mean latency (s)} \\
\cmidrule(lr){2-3}\cmidrule(lr){5-7}
 & Fixed & Evolving & & Overall & No trigger & Triggered \\
\midrule
Textures & 58.85 & \textbf{32.00} & 12.45 & 0.993 & 0.024 & 7.81 \\
iNaturalist & 17.80 & \textbf{2.85} & 18.05 & 1.549 & 0.031 & 8.44 \\
SUN & 17.40 & \textbf{8.75} & 17.38 & 1.386 & 0.043 & 7.77 \\
Places365 & 29.75 & \textbf{22.60} & 15.08 & 1.210 & 0.027 & 7.87 \\
\midrule
Average & 30.95 & \textbf{16.55} & 15.74 & 1.284 & 0.031 & 7.97 \\
\bottomrule
\end{tabular*}
\end{table}
\FloatBarrier

Evolution lowers FPR95 across all four datasets, with reductions ranging from 7.15 to 26.85 percentage points. Between 12.45\% and 18.05\% of samples trigger optimization; the remaining samples take between 24 and 43 ms on average. Triggered samples require between 7.8 and 8.4 s for detection and description optimization, resulting in overall mean latencies between 0.99 and 1.55 s. The CLIP-based detector requires approximately 1.2 GB of GPU memory in our measurements. The LLM optimizer can be hosted independently on a single GPU or accessed through a cloud API in resource-constrained scenarios, so online description evolution need not increase the local memory footprint of the detector. These results quantify the detection benefit and the additional cost of selective online updates. We next evaluate asynchronous updates as a deployment alternative to reduce waiting for detection results.
\FloatBarrier

\textbf{Asynchronous Deployment.}
We evaluate a detect-first, evolve-later variant using the same initialization, sample order, model configuration, and seed as the synchronous measurements. Each stream contains 2,000 ID and 2,000 OOD images arriving at one image per second. The foreground detector returns a score using the current descriptions, while a single background worker performs online optimization. Completed updates become available at subsequent sample boundaries, without revising earlier scores. When the worker is busy, new update requests are skipped without delaying detection.

\begin{table}[!htbp]
\centering
\caption{Performance and latency with evolution disabled (Fixed), synchronous updates (Sync), or asynchronous updates (Async, one image/s). Latency measures processing through score return, excluding input waiting and asynchronous background work. Average is the arithmetic mean across the four datasets. Bold marks the lowest FPR95 per row.}
\label{tab:async_deployment}
\small
\renewcommand{\arraystretch}{1.15}
\setlength{\tabcolsep}{3pt}
\begin{tabular*}{\linewidth}{@{\extracolsep{\fill}}lcccccc@{}}
\toprule
\multirow{2}{*}{Dataset} & \multicolumn{3}{c}{FPR95 (\%) $\downarrow$} & \multicolumn{3}{c}{Mean latency (ms)} \\
\cmidrule(lr){2-4}\cmidrule(lr){5-7}
 & \makebox[0.12\linewidth][c]{Fixed} & \makebox[0.12\linewidth][c]{Sync} & \makebox[0.12\linewidth][c]{Async} & \makebox[0.12\linewidth][c]{Fixed} & \makebox[0.12\linewidth][c]{Sync} & \makebox[0.12\linewidth][c]{Async} \\
\midrule
Textures & 58.85 & 32.00 & \textbf{31.35} & 30.1 & 993.1 & 31.5 \\
iNaturalist & 17.80 & \textbf{2.85} & 3.60 & 40.9 & 1549.1 & 37.2 \\
SUN & 17.40 & \textbf{8.75} & 8.90 & 52.6 & 1385.6 & 45.3 \\
Places365 & 29.75 & \textbf{22.60} & 24.80 & 33.7 & 1209.8 & 34.1 \\
\midrule
Average & 30.95 & \textbf{16.55} & 17.16 & 39.3 & 1284.4 & 37.0 \\
\bottomrule
\end{tabular*}
\end{table}
\FloatBarrier

Table~\ref{tab:async_deployment} shows that asynchronous deployment achieves mean processing latencies between 32 and 45 ms, close to the range of 30 to 53 ms for the fixed detector, while lowering FPR95 on all four datasets relative to fixed descriptions. Including waiting from scheduled arrival to processing, mean response latency is between 33 and 48 ms at one image per second. Average FPR95 changes from 16.55\% for synchronous evolution to 17.16\% for asynchronous evolution, a difference of 0.61 percentage points. This variant thus retains most of the detection benefit while returning results without waiting for LLM optimization. The comparison characterizes the measured scheduling policy and arrival rate; the synchronous timings are processing times from the serial evaluation, rather than response times under the same arrival schedule.
\FloatBarrier

\textbf{Robustness to Data Distribution.}
Real-world data streams may not be balanced. We evaluate our method on ImageNet-1K (ID) and Textures (OOD) under varying ID:OOD mixing ratios ranging from 1:4 to 4:1. As shown in Table~\ref{tab:ablation_mixing_ratio}, unlike baselines such as EOE and NegLabel which show fluctuating performance, our method consistently maintains a low FPR95 across all ratios. This confirms that our online evolution mechanism is robust to the prevalence of OOD samples in the test stream.

\begin{table}[!htbp]
    \centering
    \caption{Ablation study of ID:OOD mixing ratios on ImageNet-1K (ID) and Textures (OOD). Results are reported as FPR95 (\textit{$\downarrow$}).}
    \label{tab:ablation_mixing_ratio}
    \small
    \setlength\tabcolsep{10pt}
    \begin{tabular}{lccccc}
        \toprule
        \textbf{Method} & \textbf{1:4} & \textbf{1:2} & \textbf{1:1} & \textbf{2:1} & \textbf{4:1} \\
        \midrule
        \multicolumn{6}{c}{\textit{Baselines}} \\
        EOE       & 56.1 & 55.2 & 53.9 & 55.3 & 55.3 \\
        NegLabel & 53.3 & 53.1 & 51.9 & 51.8 & 52.1 \\
        \midrule
        Ours      & \textbf{23.7} & \textbf{26.4} & \textbf{29.5} & \textbf{33.3} & \textbf{36.7} \\
        \bottomrule
    \end{tabular}
\end{table}

\FloatBarrier
\textbf{Robustness to Test Stream Order.}
We evaluate five permutations of each test stream under three arrival patterns (Table~\ref{tab:stream_order}). \textit{Random} shuffles the entire stream. \textit{Imbalanced} alternates between 80\% and 20\% OOD images in successive windows of 100 images, simulating bursts of OOD arrivals while keeping the overall ratio balanced. \textit{Clustered} presents similar images consecutively. We group ImageNet and Textures images by class and use $k$-means on frozen CLIP image features to form 50 visual clusters for each of the other three OOD datasets.

\begin{table}[!htbp]
\centering
\caption{Effect of sample order on OOD detection with ImageNet-1K as the ID dataset. Results are reported as the mean and standard deviation over five permutations.}
\label{tab:stream_order}
\small
\renewcommand{\arraystretch}{1.11}
\setlength{\tabcolsep}{2pt}
\begin{tabular*}{\linewidth}{@{\extracolsep{\fill}}lccccc@{}}
\toprule
\textbf{Order} & iNaturalist & SUN & Places365 & Textures & \textbf{Average} \\
\midrule
\multicolumn{6}{c}{\textit{AUROC (\%) $\uparrow$}} \\
\addlinespace[2pt]
Random & 99.28$\pm$0.05 & 98.45$\pm$0.21 & 94.84$\pm$0.08 & 92.38$\pm$0.32 & \textbf{96.24$\pm$0.17} \\
Imbalanced & 99.30$\pm$0.04 & 98.15$\pm$0.21 & 94.61$\pm$0.19 & 92.64$\pm$0.39 & \textbf{96.18$\pm$0.13} \\
Clustered & 99.27$\pm$0.03 & 97.38$\pm$0.37 & 94.79$\pm$0.08 & 92.30$\pm$0.63 & \textbf{95.94$\pm$0.22} \\
\midrule
\multicolumn{6}{c}{\textit{FPR95 (\%) $\downarrow$}} \\
\addlinespace[2pt]
Random & 2.60$\pm$0.18 & 6.53$\pm$0.37 & 22.35$\pm$0.72 & 29.54$\pm$0.62 & \textbf{15.26$\pm$0.32} \\
Imbalanced & 2.62$\pm$0.11 & 8.01$\pm$1.15 & 23.78$\pm$0.69 & 30.07$\pm$1.01 & \textbf{16.12$\pm$0.46} \\
Clustered & 2.79$\pm$0.29 & 11.45$\pm$0.80 & 23.50$\pm$0.80 & 31.21$\pm$1.87 & \textbf{17.24$\pm$0.60} \\
\bottomrule
\end{tabular*}
\end{table}

Our method maintains strong detection performance across different sample arrival patterns. Even when OOD samples arrive in bursts or semantically similar images appear consecutively, the average AUROC remains above 95.9\%, varying by at most 0.30 percentage points across the three settings. These results demonstrate the robustness of our online description refinement to variations in sample arrival order and highlight its potential for real-world applications with non-uniform data streams.

\FloatBarrier
\subsection{Adaptability to Dynamically Changing OOD Test Environments}
A common challenge with test-time adaptation methods is the risk of catastrophic forgetting, especially when learning from incremental data. To evaluate this, we designed a benchmark simulating the evolution of OOD distributions (e.g., $D^{t_0}_{ood} \rightarrow D^{t_1}_{ood}$).

Table~\ref{tab:ood_exp_combined} presents the results. In the scenario where OOD distribution evolves from iNaturalist to Textures, the FPR95 on Textures improved significantly from 57.75\% ($t_1$) to 27.90\% ($t_2$), demonstrating successful adaptation. Crucially, the performance on iNaturalist remained low (2.55\% $\rightarrow$ 2.85\%), showing minimal degradation. Similar stable results are observed in the reverse setting (Textures $\rightarrow$ iNaturalist). These results show that our framework mitigates catastrophic forgetting in the evaluated dynamic online scenarios.

\begin{table}[!htbp]
\centering
\caption{OOD Detection Performance (FPR95$\downarrow$) of Our Method in Dynamically Changed OOD Scenarios.}
\label{tab:ood_exp_combined}
\small
\setlength\tabcolsep{10pt}
\begin{tabular}{lccc}
\toprule
\textbf{OOD Dataset} & \textbf{$t_0$: Initial} & \textbf{$t_1$: Env. Changed} & \textbf{$t_2$: Ended} \\
\midrule
\multicolumn{4}{c}{\textit{Env. OOD: iNaturalist $\rightarrow$ Textures}}\\
iNaturalist & 12.85 & 2.55 & 2.85 \\
Textures & 59.35 & 57.75 & 27.90 \\
\midrule
\multicolumn{4}{c}{\textit{Env. OOD: Textures $\rightarrow$ iNaturalist }}\\
iNaturalist & 12.85 & 18.55 & 3.75 \\
Textures & 59.35 & 28.90 & 25.15 \\
\bottomrule
\end{tabular}
\end{table}

\FloatBarrier
\section{Conclusions}
\label{sec:conclusions}
This work presents an evolvable OOD detection framework that adapts textual OOD knowledge during testing while keeping both vision-language model and LLM parameters frozen. Semantic-induced optimization uses description-score pairs to guide LLM-based refinement, while an adaptive outlier filter selects informative samples for online evolution. Experiments across far-OOD, near-OOD, and fine-grained OOD settings show that updating the description set improves detection across diverse shifts. The learned state remains accessible as human-readable text, allowing researchers and practitioners to inspect the knowledge used by the detector and analyze how it changes with the test environment.

The framework provides a basis for adapting frozen vision-language models through explicit semantic knowledge rather than parameter updates. Its main limitation is the computational overhead of invoking an LLM for selected samples, particularly in latency-sensitive streams. Our asynchronous deployment study shows that separating immediate detection from background description updates reduces response latency while retaining most of the detection benefit. Future work will investigate lightweight generation, more efficient sample selection and update scheduling, and mechanisms that improve semantic coverage while suppressing misleading descriptions. Evaluating these strategies under faster and more diverse data streams will further clarify the practical scope of evolvable OOD detection.

\section{Impact Statements}
OOD detection is fundamental for deploying machine learning systems in real-world environments. Our framework leverages LLMs to dynamically update OOD detection capabilities, enabling identification of novel data distributions. While this approach significantly improves model robustness and adaptability, it presents several challenges. The use of LLMs may introduce biases and generate unreliable descriptions, particularly concerning in safety-critical applications. Although LLMs enhance semantic understanding, their deployment requires careful consideration of fairness, interpretability, and potential misuse. Future research directions include developing robust safety mechanisms and ensuring transparent, unbiased operation in dynamic environments.

\section{CRediT Authorship Contribution Statement}
\textbf{Haiyun Yao:} Conceptualization, Methodology, Software, Validation, Formal analysis, Investigation, Data curation, Writing - original draft, Visualization.
\textbf{Tingting Yu:} Validation, Writing - review \& editing.
\textbf{Rui Chen:} Validation, Writing - review \& editing.
\textbf{Hang Zhang:} Validation, Writing - review \& editing.
\textbf{Tao Luo:} Validation, Writing - review \& editing.
\textbf{Changqing Zhang:} Conceptualization, Resources, Supervision, Project administration, Funding acquisition, Writing - review \& editing.
\textbf{Zongbo Han:} Methodology, Validation, Writing - review \& editing.

\section{Acknowledgments}
This work was supported by the National Key R\&D Program of China (Grant No. 2025YFF0515603), and the National Natural Science Foundation of China (Grant Nos. 62376193 and 61925602).

\section*{Declaration of generative AI and AI-assisted technologies in the manuscript preparation process}
During the preparation of this work, the authors used OpenAI Codex to assist with language refinement and consistency checks. After using this tool, the authors reviewed and edited the content as needed and take full responsibility for the content of the published article.

\FloatBarrier
\end{document}